\documentclass[10pt,twocolumn,letterpaper]{article}

\usepackage[pagenumbers]{cvpr}% To produce the REVIEW version
\usepackage{booktabs,multirow}
\usepackage{xcolor,colortbl}
\usepackage{cuted,caption,adjustbox}
\usepackage{cuted}
\usepackage{tcolorbox}
\usepackage{float}
\tcbuselibrary{listings,breakable,skins}
\usepackage{pifont}
\newcommand{\xmark}{\ding{55}}
\usepackage{tabularx}
\usepackage{array}
\usepackage[table]{xcolor}

\definecolor{cvprblue}{rgb}{0.21,0.49,0.74}
\usepackage[pagebackref,breaklinks,colorlinks,allcolors=cvprblue]{hyperref}

\def\confName{CVPR}
\def\confYear{2027}

\title{MIRA: Multimodal Interleaved Reasoning with Adaptive Visual Tokens}

\author{
Kuei-Chun Wang$^{1}$ \quad
Hung-Kai Chung$^{1}$ \quad
Chang-Hsun Wu$^{1}$ \\[3pt]
Yu-Yang Sheng$^{1}$ \quad
Chi-Pin Huang$^{2}$ \quad
Yu-Chiang Frank Wang$^{2}$ \\[5pt]
$^{1}$National Taiwan University \quad
$^{2}$NVIDIA
}

\begin{document}
\maketitle
\begin{strip}
    \centering
    \includegraphics[width=0.9\linewidth]{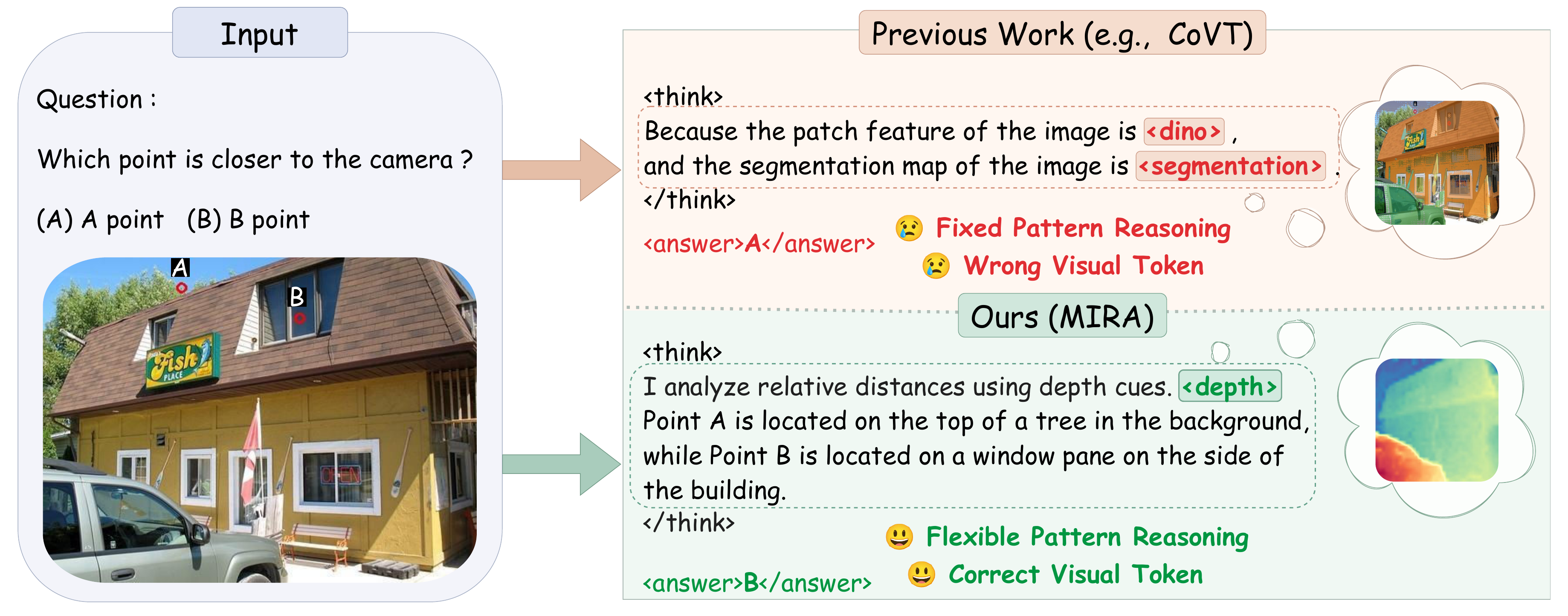}
    \captionof{figure}{\textbf{Illustration of adaptive visual token selection and visually grounded reasoning in MIRA.} Given a spatially demanding task (relative depth estimation), MIRA (bottom) demonstrates context-driven adaptability by dynamically selecting task-relevant visual tokens (e.g., depth), whereas CoVT~\cite{qin2025chain} (top) relies on fixed reasoning patterns and retrieves task-irrelevant tokens.}
    \label{fig:teaser}
\end{strip}

\begin{abstract}

Vision-Language Models (VLMs) have demonstrated remarkable semantic understanding. Yet, their reliance on discrete linguistic tokens fundamentally bottlenecks performance on vision-centric tasks that demand fine-grained perceptual understanding, such as spatial localization, depth estimation, and detailed visual recognition. Recent advances in latent reasoning attempt to mitigate this by operating in continuous spaces. However, current latent methods either lack meaningful visual representations or adopt fixed reasoning templates that generate a predetermined set of visual tokens regardless of the input task. To overcome these limitations, we propose MIRA (\textbf{M}ultimodal \textbf{I}nterleaved \textbf{R}easoning with \textbf{A}daptive Visual Tokens), a novel framework that augments the conventional text vocabulary with continuous visual latent tokens distilled from vision foundation models. Our generated sequences seamlessly alternate between text and visual tokens, forming an interpretable interleaved reasoning chain. We further introduce Interleaved Reasoning Policy Optimization (IRPO), which incentivizes the model to actively select task-relevant visual tokens while preserving perceptual fidelity. Extensive evaluations demonstrate that MIRA significantly improves spatial and functional reasoning capabilities across diverse vision-centric benchmarks. Our project page is available at \url{https://kueichun3748.github.io/MIRA-project-page/}.
\end{abstract}    
\section{Introduction}
\label{sec:intro}

Vision-Language Models (VLMs)~\citep{Qwen2.5-VL, liu2024llavanext, liu2023visual, liu2025nvila, team2024gemini, zhu2025internvl3} have achieved remarkable progress across a wide range of multimodal tasks. By integrating continuous visual representations into the language embedding space, modern VLMs successfully harness the reasoning capabilities of large language models for multimodal understanding. However, their reliance on discrete linguistic tokens for reasoning introduces a significant semantic bottleneck~\citep{yang2025machine}. While language effectively captures high-level semantic concepts, it struggles to preserve dense visual information, including spatial relationships, geometric structures, and fine-grained visual details~\citep{liu2025spatial, pham2025multimodal}. Consequently, even state-of-the-art VLMs struggle with object counting, relative depth estimation, and fine-grained spatial reasoning~\citep{chen2025think, yang2025mindjourney}, tasks that demand direct visual perception rather than linguistic verbalization.

A natural approach to mitigate this limitation is to reintroduce visual information through external tools during reasoning. Several methods leverage auxiliary models to edit images~\citep{wu2026vtoolr}, or crop and re-encode salient image regions within the VLM reasoning process~\citep{su2025pixel, zheng2026deepeyes}. Although these tool-augmented approaches ground textual reasoning with fine-grained visual evidence, they come with notable drawbacks. First, because re-encoding image regions necessitates re-feeding and processing a large number of additional visual tokens at each reasoning step, these methods incur high inference costs and latency~\citep{qin2025chain}. Moreover, while these methods are effective in retrieving relevant visual details, reasoning purely in text limits their ability to carry rich visual semantic information across reasoning steps~\citep{li2026latent}. These limitations motivate a shift from external tool-augmented reasoning toward approaches that internalize visual processing within the model itself.

Along this direction, recent works~\citep{li2026latent, wang2025monetreasoninglatentvisual, yang2025machine} have explored internalizing tool-use by replacing discrete tool-calls with continuous latent embeddings within the reasoning chain. While this avoids the high latency of external tools, the resulting representations remain abstract and cannot be decoded into interpretable visual evidence. To address this, several methods further introduce visual alignment, where latent tokens are supervised by vision foundation models to preserve grounded perceptual meaning~\citep{chen2025think, jeon2026vision, qin2025chain}. Although these methods successfully inject richer visual semantics into the reasoning process, they often adopt fixed reasoning templates, generating a predetermined set of visual tokens regardless of the input task rather than actively selecting task-relevant features. These limitations highlight a key gap, as current methods either lack explicit visual grounding or fail to adaptively select and integrate task-relevant visual representations into the reasoning process.

To bridge this gap, we propose \textbf{MIRA}
(\textbf{M}ultimodal \textbf{I}nterleaved
\textbf{R}easoning with \textbf{A}daptive Visual Tokens),
a two-stage training framework that builds on the
VFM-aligned token vocabulary of CoVT~\citep{qin2025chain}
and enables VLMs to adaptively select task-relevant visual
representations throughout the reasoning process.
As illustrated in Figure~\ref{fig:teaser},
MIRA dynamically interleaves textual reasoning with
selected visual tokens, making modality-selection
decisions explicit and interpretable.
In the first stage, we curate 43K interleaved reasoning
traces and perform Interleaved Supervised Fine-Tuning
(SFT), combining language modeling with visual alignment
objectives to establish interleaved reasoning capabilities.
We then introduce Interleaved Reasoning Policy
Optimization (IRPO), which incentivizes adaptive
selection of task-relevant visual tokens through an
F1-based token-selection reward, while a visual alignment
loss maintains their alignment with vision foundation
model representations throughout optimization.
Extensive experiments demonstrate that MIRA achieves
higher average performance than the evaluated VLM
reasoning and latent reasoning baselines across
diverse vision-centric benchmarks.

Our main contributions are summarized as follows.
\begin{itemize}
    
    \item We propose MIRA, a framework for adaptive interleaved visual reasoning built on VFM-aligned visual tokens. Using 43K curated reasoning traces, we train VLMs to integrate
    task-relevant visual modalities into textual reasoning beyond fixed templates.

    \item We introduce Interleaved Reasoning Policy Optimization (IRPO), which combines a novel F1-based token reward for adaptive visual token selection with a dense reconstruction loss that preserves perceptual fidelity.

    \item We not only achieve significant performance gains across diverse vision-centric benchmarks, outperforming the Qwen2.5-VL baseline by an average of 7.4\%, but also provide a more interpretable visual reasoning trace.
\end{itemize}

\section{Related Works}
\label{sec:related_works}

\subsection{Reasoning in Vision-Language Models}
Inspired by the success of DeepSeek-R1~\cite{guo2025deepseek}, reinforcement learning (RL) has emerged as the predominant paradigm for eliciting chain-of-thought (CoT) reasoning in vision-language models (VLMs), superseding earlier SFT-based approaches~\cite{jiang2024mantis, shao2024visual, xu2025llava}. Subsequent efforts explore diverse training recipes~\cite{chen2025sft, chen2025advancing, wei2025advancing} and reward designs~\cite{fan2025grit, wang2026traceable, wang2026perceptionaware, zhang2025r1}. Beyond outcome-based rewards, several works introduce perception-aware reward signals. VisionReasoner~\cite{liu2026visionreasoner} adopts bounding-box rewards, Visionary-R1~\cite{xia2025visionary} incorporates auxiliary caption rewards, and Vision-SR1~\cite{li2026visionsr} proposes a self-rewarding mechanism based on caption utility for answer prediction. Another line of work pursues tool-augmented reasoning, where VLMs invoke auxiliary visual operations during inference. Visual Sketchpad~\cite{hu2024visual} draws intermediate sketches via specialist vision models, VTool-R1~\cite{wu2026vtoolr} applies Python-based visual editing, and others~\cite{qi2025cogcomvisuallanguagemodel, sarch2025grounded, su2025pixel, zheng2026deepeyes} adopt cropping to reintroduce salient patches into the reasoning chain. Despite these advances, all such methods confine reasoning to the discrete text modality, either discarding fine-grained spatial and appearance details when projecting continuous visual signals into language tokens, or relying on external tools whose asynchronous multi-turn invocations re-feed a large number of additional visual tokens at each reasoning step, incurring substantial inference overhead.

\subsection{Latent Visual Reasoning}
Recent efforts seek to address the aforementioned limitations by augmenting the reasoning chain with continuous latent representations~\cite{chen2025reasoning, li2026latent, liu2025reasoning, qin2025chain, tong2025sketch, wang2025monetreasoninglatentvisual, yang2025machine, zhang2026crystal}. Mirage~\cite{yang2025machine} introduces latent visual tokens as compact intermediate representations during reasoning, bypassing the computational overhead of pixel-level decoding. LVR~\cite{li2026latent} generates a dedicated sequence of continuous visual embeddings before formulating the final textual answer, optimizing the latents through a direct application of GRPO. Monet~\cite{wang2025monetreasoninglatentvisual} further proposes Visual Latent Policy Optimization (VLPO) to enable reinforcement learning in continuous spaces by approximating the generation likelihood of latent representations. However, the latent representations in these methods remain abstract and cannot be decoded into interpretable visual evidence, limiting their fidelity in conveying visual semantics during reasoning. CoVT~\cite{qin2025chain} takes a different route by imposing visual alignment through foundation models (\emph{e.g.}, SAM~\cite{kirillov2023segment}, DINOv2~\cite{oquab2024dinov}, Depth Anything v2~\cite{yang2024depth}, and PidiNet~\cite{su2021pixel}), but its reasoning pattern remains rigid and passive, generating a predetermined set of visual tokens regardless of the input task. To bridge these gaps, we aim to simultaneously endow latent representations with interpretable visual semantics and realize a truly adaptive interleaved latent reasoning paradigm.
\section{Method}
\label{sec:method}

\subsection{Problem Formulation}

We first define the standard setting for Vision-Language Models (VLMs). Given an input image $\mathbf{I}$ and a textual query $\mathbf{Q}$, a model $\mathcal{M}$ parameterized by $\theta$ generates an output sequence $\mathbf{y} = (y_1, \ldots, y_T)$ by modeling the conditional probability:
\begin{equation}
p_\theta(\mathbf{y} \mid \mathbf{I}, \mathbf{Q}) = \prod_{t=1}^{T} p_\theta(y_t \mid y_{<t}, \mathbf{I}, \mathbf{Q}).
\end{equation}
  
%To overcome the semantic bottleneck of text-only reasoning, we propose MIRA, a unified framework that enables adaptive multi-modal reasoning by augmenting the standard text vocabulary with visual latent tokens. Formally, the unified vocabulary is defined as $\mathcal{V}' = \mathcal{V}_{\text{txt}} \cup \mathcal{V}_{\text{vis}}$, where $\mathcal{V}_{\text{vis}}$ consists of task-specific tokens (e.g., \texttt{<|sam\_pad|>}, \texttt{<|dino\_pad|>} and \texttt{<|depth\_pad|>}), each corresponding to a specific visual modality. For each visual latent token $y_t \in \mathcal{V}_{\text{vis}}$, the corresponding output hidden state $h_{\text{vis}}$ is aligned with representations from pre-trained vision foundation models (Sec.~\ref{ssec:ISFT}). Crucially, these hidden states can be optionally decoded by modality-specific decoders into interpretable visual outputs (e.g., segmentation, depth, or dense feature maps), providing explicit visual grounding throughout the reasoning chain. To optimize this framework, we adopt a two-stage training pipeline consisting of Interleaved Supervised Fine-Tuning (Sec.~\ref{ssec:ISFT}) and Interleaved Reasoning Policy Optimization (Sec.~\ref{ssec:IRPO}), and detail our inference strategy in Sec.~\ref{ssec:Inference}.

To overcome the semantic bottleneck of text-only reasoning, we propose MIRA, a unified framework that enables adaptive multimodal reasoning by interleaving textual reasoning with visual latent tokens. Formally, the unified vocabulary is defined as $\mathcal{V}' = \mathcal{V}_{\text{txt}} \cup \mathcal{V}_{\text{vis}}$, where $\mathcal{V}_{\text{vis}}$ consists of modality-specific tokens (e.g., \texttt{<|sam\_pad|>}, \texttt{<|dino\_pad|>} and \texttt{<|depth\_pad|>}), corresponding to segmentation, semantic, and depth representations, respectively. For each visual latent token $y_t \in \mathcal{V}_{\text{vis}}$, the corresponding output hidden state $h_{\text{vis}}$ is aligned with representations from pre-trained vision foundation models (Sec.~\ref{ssec:ISFT}). Crucially, these grounded hidden states can be optionally decoded by modality-specific decoders into interpretable visual outputs (e.g., segmentation masks, depth maps, or dense feature maps), making the visual information embedded in the reasoning chain explicitly interpretable. To optimize this framework, we adopt a two-stage training pipeline consisting of Interleaved Supervised Fine-Tuning (Sec.~\ref{ssec:ISFT}) and Interleaved Reasoning Policy Optimization (Sec.~\ref{ssec:IRPO}), and detail our inference strategy in Sec.~\ref{ssec:Inference}.

\subsection{Interleaved Supervised Fine-Tuning}
\label{ssec:ISFT}

%To construct the dataset for interleaved supervised fine-tuning, we leverage Gemini 3 Flash~\cite{team2024gemini} to synthesize reasoning traces, as illustrated in Fig.~\ref{fig:method} (left). To ensure logical correctness, we explicitly provide the teacher model with the ground-truth answer for each query, alongside precise functional definitions for each visual latent token and few-shot examples demonstrating their integration. Detailed prompt templates and examples used for data generation are provided in the Appendix~\ref{appendix:prompts}.

\begin{figure*}[t!]
    \centering
    \includegraphics[width=1\linewidth]{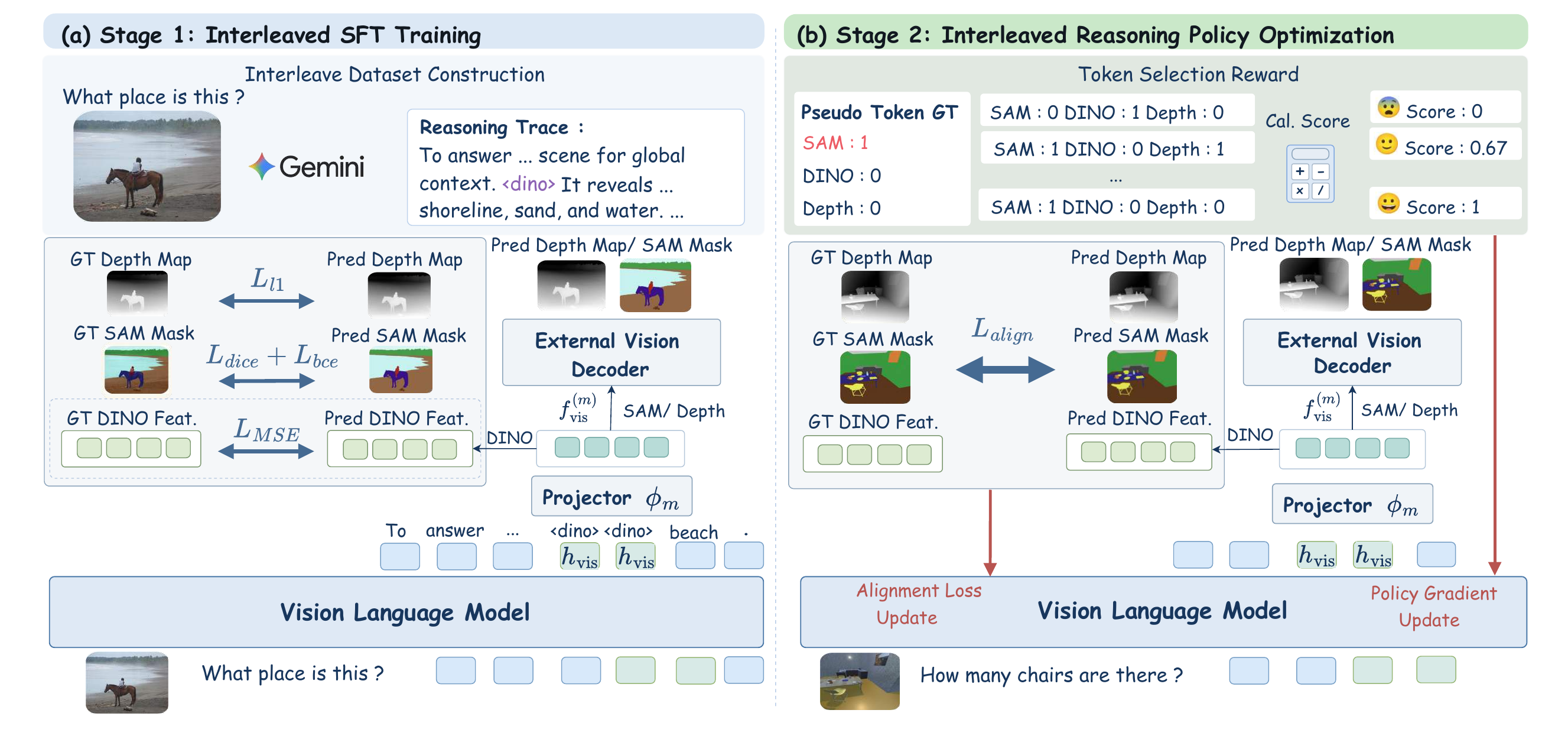}
    % \caption{\textbf{Overview of MIRA.} In Stage 1 (left), the VLM is trained via interleaved SFT on Gemini-generated reasoning traces, jointly with vision foundation models. In Stage 2 (right), the model is refined using IRPO with F1-based token-selection rewards and an alignment loss.}
    \caption{\textbf{Overview of the two-stage MIRA framework.} \textbf{Stage 1 (left): Interleaved SFT Training.} The VLM model learns to interleave textual reasoning and visual tokens seamlessly. \textbf{Stage 2 (right): Interleaved Reasoning Policy Optimization.} The model learns to adaptively utilize task-relevant visual tokens guided by a token-selection reward, while simultaneously preserving visual interpretability through alignment regularization.}
    \label{fig:method}
\end{figure*}

\paragraph{Interleaved Dataset Synthesis.}
To construct the interleaved SFT dataset, we leverage Gemini 3 Flash~\cite{team2024gemini} to synthesize reasoning traces, as illustrated in Fig.~\ref{fig:method} (left). To improve the correctness and consistency of the synthesized traces, we provide the teacher model with the ground-truth answer, functional definitions of the visual latent tokens, and few-shot interleaved reasoning examples. We then apply rule-based post-processing to filter out incorrectly formatted traces and invalid visual-token sequences. Full prompts and filtering rules are provided in Appendix~\ref{appendix:prompts}.

\paragraph{Objective Optimization.}

%To equip visual latent tokens with grounded perceptual meaning, we align output hidden state of each token with representations from pre-trained vision foundation models. Following CoVT~\cite{qin2025chain}, we adopt modality-specific projection heads with loss functions tailored to each modality. Let $h_{\text{vis}}^{(m)}$ denote the continuous hidden state associated with a visual latent token of modality $m$, and $\phi_m$ be the dedicated projection head as illustrated in Fig.~\ref{fig:method}. The projector $\phi_m$ maps each hidden state to a projected feature $f_{\text{vis}}^{(m)} = \phi_m(h_{\text{vis}}^{(m)})$ in the representational space of the foundation model. For SAM~\cite{kirillov2023segment} and Depth~\cite{yang2024depth}, $f_{\text{vis}}^{(m)}$ is further processed by an external vision decoder to produce structured outputs (masks and depth maps), supervised by Dice and Binary Cross-Entropy (BCE) losses for SAM and an $L_1$ loss for Depth. For DINO~\cite{oquab2024dinov}, $f_{\text{vis}}^{(\text{DINO})}$ is aligned directly to dense semantic feature fields via Mean Squared Error (MSE). The total alignment loss aggregates these modality-specific objectives:

To equip visual latent tokens with grounded perceptual meaning, we align their output hidden states with representations from pre-trained vision foundation models. Following CoVT~\cite{qin2025chain}, we adopt modality-specific projection heads and alignment objectives tailored to each visual modality. Let $h_{\text{vis}}^{(m)}$ denote the hidden state of modality $m$, and $\phi_m$ its corresponding projection head, which maps the hidden state to $f_{\text{vis}}^{(m)}=\phi_m(h_{\text{vis}}^{(m)})$. For SAM~\cite{kirillov2023segment} and Depth~\cite{yang2024depth}, modality-specific decoders map the projected features $f_{\text{vis}}^{(m)}$ to segmentation masks and depth maps. These outputs are supervised using Dice and binary cross-entropy (BCE) losses for SAM and an $L_1$ loss for Depth. For DINO~\cite{oquab2024dinov}, the projected features are directly aligned with dense semantic features using mean squared error (MSE). The total alignment loss combines these modality-specific objectives.
\begin{equation}
\label{eq:align}
\mathcal{L}_{\text{align}}
=
\sum_{m \in \{\text{SAM}, \text{Depth}, \text{DINO}\}}
\mathcal{L}_m.
\end{equation}

The final SFT objective combines the standard cross-entropy loss with the visual alignment loss:
\begin{equation}
\label{eq:total}
\mathcal{L}
=
\mathcal{L}_{\text{ce}}
+
\lambda \mathcal{L}_{\text{align}},
\end{equation}
where $\lambda$ balances language modeling and visual alignment.

\subsection{Interleaved Reasoning Policy Optimization}
\label{ssec:IRPO}

While Stage 1 equips the model with grounded interleaved reasoning capabilities, standard outcome-based reinforcement learning primarily supervises final-answer correctness, providing limited guidance on the intermediate perceptual reasoning process. Consequently, correct answers may still be rewarded despite irrelevant modality choices or poorly grounded visual representations. To address this gap, we introduce Interleaved Reasoning Policy Optimization (IRPO), which augments GRPO with an F1-based token-selection reward to encourage task-relevant modality selection and a visual alignment regularizer to preserve the perceptual meaning of visual hidden states.

\paragraph{Token-Selection Reward.}

%To incentivize adaptive token invocation, we introduce a F1-based token-selection reward ($r_{\text{F1}}$). For each image-question pair, we leverage Gemini 3 Flash~\cite{team2024gemini} to generate a pseudo ground-truth set $\mathcal{G} \subseteq \{\texttt{<|sam\_pad|>}, \texttt{<|dino\_pad|>}, \texttt{<|depth\_pad|>}\}$ specifying the visual modalities required to derive the answer, which serves as weak supervision to guide the policy's exploration. Let $\hat{\mathcal{G}}$ denote the set of visual latent tokens actually invoked by the model. We compute the F1 score between $\hat{\mathcal{G}}$ and $\mathcal{G}$:
%\begin{equation}
%\label{eq:f1_reward}
%r_{\text{F1}} = \frac{2 \cdot |\hat{\mathcal{G}} \cap \mathcal{G}|}{|\hat{\mathcal{G}}| + |\mathcal{G}|}.
%\end{equation}
%By jointly balancing precision and recall, $r_{\text{F1}}$ penalizes both excessive triggering and insufficient usage, encouraging the model to invoke visual latent tokens only when essential.

%The composite reward combines $r_{\text{F1}}$ with a standard answer reward ($r_{\text{ans}}$) for final-answer correctness and a format reward ($r_{\text{fmt}}$) enforcing structured outputs (e.g., \texttt{<think>}...\texttt{</think>} and \texttt{<answer>}...\texttt{</answer>}):
%\begin{equation}
%\label{eq:reward_total}
%R_t = r_{\text{ans}} + r_{\text{fmt}} + \omega_{\text{F1}} r_{\text{F1}},
%\end{equation}
%where $\omega_{\text{F1}}$ weights the contribution of the token-selection reward.

To explicitly supervise intermediate perceptual decisions, we introduce an F1-based token-selection reward ($r_{\text{F1}}$). For each image-question pair, we use Gemini 3 Flash~\cite{team2024gemini} to generate a pseudo ground-truth set $\mathcal{G} \subseteq \{\texttt{<|sam\_pad|>}, \texttt{<|dino\_pad|>}, \texttt{<|depth\_pad|>}\}$ specifying the visual modalities required to answer the question. We verify these pseudo labels against human annotations in Appendix~\ref{appendix:gemini_pseudo_label_quality}. Let $\hat{\mathcal{G}}$ denote the modalities invoked by the model in its reasoning trace. We compute the F1 score between $\hat{\mathcal{G}}$ and $\mathcal{G}$:
\begin{equation}
\label{eq:f1_reward}
r_{\text{F1}} = \frac{2 \cdot |\hat{\mathcal{G}} \cap \mathcal{G}|}{|\hat{\mathcal{G}}| + |\mathcal{G}|}.
\end{equation}
By jointly balancing precision and recall, $r_{\text{F1}}$ discourages the inclusion of irrelevant modalities and the omission of relevant ones, guiding the model's modality-selection decisions beyond final-answer correctness.

The composite reward combines $r_{\text{F1}}$ with a standard answer reward ($r_{\text{ans}}$) for final-answer correctness and a format reward ($r_{\text{fmt}}$) enforcing structured outputs (e.g., \texttt{<think>}...\texttt{</think>} and \texttt{<answer>}...\texttt{</answer>}):
\begin{equation}
\label{eq:reward_total}
R = r_{\text{ans}} + r_{\text{fmt}} + \omega_{\text{F1}} r_{\text{F1}},
\end{equation}
where $\omega_{\text{F1}}$ weights the contribution of the token-selection reward.

\paragraph{Policy Optimization with Alignment Regularization.}

We optimize the composite reward $R$ via Group Relative Policy Optimization (GRPO)~\cite{guo2025deepseek}. To ensure the visual hidden states remain decodable into interpretable visual outputs throughout RL updates, we further augment GRPO with the alignment regularizer $\mathcal{L}_{\text{align}}$ from Eq.~\ref{eq:align}. The core GRPO objective optimizes the reasoning policy while constraining updates via a KL penalty:
\begin{equation}
\label{eq:grpo}
\begin{aligned}
\mathcal{L}_{\text{GRPO}}
&= -\mathbb{E}\Bigl[
    \min\bigl(
        \rho_t(\theta)\hat{A}_t,
        \bar{\rho}_t(\theta)\hat{A}_t
    \bigr)
    \Bigr]\\
&\quad + \lambda_{\text{KL}}\mathbb{E}\left[
    \log\frac{\pi_\theta(a_t\mid s_t)}
             {\pi_{\text{ref}}(a_t\mid s_t)}
    \right].
\end{aligned}
\end{equation}

where $\rho_t(\theta)
= \frac{\pi_\theta(a_t\mid s_t)}
       {\pi_{\text{old}}(a_t\mid s_t)}$
is the probability ratio,
$\bar{\rho}_t(\theta)
= \operatorname{clip}(\rho_t(\theta),1-\epsilon_l,1+\epsilon_h)$
is its clipped counterpart, and $\hat{A}_t$ is the advantage
estimated from the reward $R$.
The parameters $\epsilon_l$ and $\epsilon_h$ specify the
clipping interval $[1-\epsilon_l,1+\epsilon_h]$.The overall training objective is:
\begin{equation}
\label{eq:rl_total}
\mathcal{L} = \mathcal{L}_{\text{GRPO}} + \lambda_{\text{align}} \mathcal{L}_{\text{align}},
\end{equation}
where $\lambda_{\text{align}}$ scales the alignment regularization.

\begin{table*}[t]
    \centering
    \caption{
        Comparison with closed-source models, VLM reasoning models,
        and latent reasoning models on vision-centric benchmarks.
        Avg. is computed over V*, BLINK, CV-Bench (2D, 3D),
        and HRBench (4K, 8K).
        Our results are reported as mean $\pm$ standard deviation
        over three random seeds.
        \textbf{Bold} and \underline{underline} indicate the
        best and second-best results, respectively.
    }
    \label{tab:main_results}

    \small
    \setlength{\tabcolsep}{4.2pt}
    \renewcommand{\arraystretch}{1.12}

    \begin{tabularx}{\textwidth}{
    @{}l*{11}{>{\centering\arraybackslash}X}@{}}
        \toprule

        \multirow{3}{*}{\textbf{Model}}
        & \multirow{3}{*}{\textbf{V*}}
        & \multirow{3}{*}{\textbf{BLINK}}
        & \multicolumn{6}{c}{\textbf{CV-Bench}}
        & \multicolumn{2}{c}{\textbf{HRBench}}
        & \multirow{3}{*}{\textbf{Avg.}} \\

        \cmidrule(lr){4-9}
        \cmidrule(lr){10-11}

        & & &
        \multicolumn{3}{c}{2D}
        & \multicolumn{3}{c}{3D}
        & \multirow{2}{*}{4K}
        & \multirow{2}{*}{8K}
        & \\

        \cmidrule(lr){4-6}
        \cmidrule(lr){7-9}

        & & &
        Count & Rel. & Avg.
        & Depth & Dist. & Avg.
        & & & \\

        % ===== Closed-Source Models =====
        \midrule
        \rowcolor{gray!12}
        \multicolumn{12}{@{}l}{
            \textit{Closed-Source Models}
        } \\[2pt]

        Claude-4-Sonnet
        & 15.2 & 39.6
        & -- & -- & --
        & -- & -- & --
        & 32.3 & 22.7 & -- \\

        GPT-4o
        & 45.9 & \textbf{63.0}
        & -- & -- & --
        & -- & -- & --
        & 50.6 & 46.7 & -- \\

        \addlinespace[5pt]

        % ===== Base Model =====
        \midrule
        \rowcolor{gray!12}
        \multicolumn{12}{@{}l}{
            \textit{Open-Source Base Model}
        } \\[2pt]

        Qwen2.5-VL-7B~\cite{Qwen2.5-VL}
        & 76.4 & 55.7
        & 67.5 & 81.6 & 74.5
        & 77.6 & 71.3 & 74.5
        & 68.6 & 64.9 & 69.1 \\

        \addlinespace[5pt]

        % ===== VLM Reasoning Models =====
        \midrule
        \rowcolor{gray!12}
        \multicolumn{12}{@{}l}{
            \textit{VLM Reasoning Models}
        } \\[2pt]

        R1-OneVision-7B~\cite{yang2025r1}
        & 60.7 & 48.6
        & 63.7 & 72.4 & 68.0
        & 65.2 & 68.0 & 66.6
        & 62.3 & 53.6 & 60.0 \\

        Ocean-R1~\cite{ming2025ocean}
        & 78.0 & 57.2
        & \underline{71.2} & 83.4 & \underline{77.3}
        & 83.8 & 81.8 & 82.5
        & 72.4 & 68.4 & 72.6 \\

        \addlinespace[5pt]

        % ===== Latent Reasoning Models =====
        \midrule
        \rowcolor{gray!12}
        \multicolumn{12}{@{}l}{
            \textit{Latent Reasoning Models}
        } \\[2pt]

        LVR~\cite{li2026latent}
        & 80.6 & 52.5
        & 67.2 & \underline{84.9} & 75.2
        & 83.2 & 74.5 & 78.8
        & 69.6 & 66.1 & 70.5 \\

        Monet~\cite{wang2025monetreasoninglatentvisual}
        & \textbf{83.3} & 53.1
        & 68.2 & 79.0 & 73.6
        & 75.0 & 71.3 & 73.2
        & 71.0 & 68.0 & 70.4 \\

        CoVT~\cite{qin2025chain}
        & 78.0 & 56.0
        & 68.1 & 82.5 & 75.3
        & 86.7 & \underline{82.8} & \underline{84.8}
        & 71.0 & 69.4 & 72.4 \\

        CrystaL~\cite{zhang2026crystal}
        & \underline{82.7} & 55.7
        & 69.3 & 83.5 & 76.4
        & \underline{87.8} & 81.3 & 84.6
        & \underline{73.3} & \underline{71.1}
        & \underline{74.0} \\

        \addlinespace[3pt]

        % ===== Ours =====
        \rowcolor{blue!6}
        \textbf{MIRA (Ours)}
        & \textbf{83.3}
        & \underline{58.6}
        & \textbf{75.9}
        & \textbf{86.2}
        & \textbf{81.1}
        & \textbf{91.3}
        & \textbf{83.4}
        & \textbf{87.3}
        & \textbf{76.8}
        & \textbf{71.7}
        & \textbf{76.5} \\

        \rowcolor{blue!6}
        \quad $\pm$ Std.
        & $\pm 0.6$
        & $\pm 0.7$
        & $\pm 0.4$
        & $\pm 0.2$
        & $\pm 0.2$
        & $\pm 1.2$
        & $\pm 1.2$
        & $\pm 1.0$
        & $\pm 0.8$
        & $\pm 0.4$
        & $\pm 0.2$ \\

        \bottomrule
    \end{tabularx}

\end{table*}

\subsection{Inference}
\label{ssec:Inference}

%At inference, the model autoregressively generates a sequence $\mathbf{y}$ that adaptively interleaves text and visual latent tokens. Guided by the policy learned via IRPO, the model decides which visual modalities to invoke and when, producing reasoning traces tailored to each task without external tool calls or auxiliary image inputs. Each visual latent token's hidden state serves as intermediate perceptual context for subsequent reasoning. When interpretability is desired, these hidden states can be \emph{optionally} decoded by modality-specific projection heads and the corresponding foundation models into structured visual outputs (e.g., segmentation or depth maps). Otherwise, the model operates directly on the latent visual tokens without decoding, maintaining inference efficiency.

At inference, the model autoregressively generates a sequence $\mathbf{y}$ that adaptively interleaves text and visual latent tokens. Following the learned interleaved reasoning policy, the model decides which visual modalities to invoke and when, producing reasoning traces tailored to each task without external tool calls or auxiliary image inputs. The hidden states of generated visual latent tokens serve as intermediate perceptual context for subsequent reasoning. When interpretability is desired, these hidden states can be \emph{optionally} decoded by modality-specific projection heads and decoders into structured visual outputs (e.g., segmentation or depth maps). Otherwise, the model reasons directly over the latent visual representations without decoding, avoiding additional decoding overhead.
\section{Experiment}
\label{sec:experiments}

\subsection{Experimental Setup}
\label{ssec:exp_setup}

\paragraph{Implementation details.}

For Stage 1 (Interleaved SFT), we use a learning rate of $2 \times 10^{-5}$ and set the alignment loss coefficient ($\lambda$ in Eq.~\ref{eq:total}) to 0.75. The model is initialized from a Qwen2.5-VL-7B-based checkpoint with the VFM-aligned token vocabulary from CoVT~\cite{qin2025chain}, covering SAM~\cite{kirillov2023segment}, DINOv2~\cite{oquab2024dinov}, and Depth Anything v2~\cite{yang2024depth}. For Stage 2 (IRPO), we build on EasyR1~\cite{zheng2025easyr1} and train for 200 steps with a global batch size of 128 and 5 rollouts per prompt. We set $\lambda_{\text{align}}=5 \times 10^{-3}$ (Eq.~\ref{eq:rl_total}) and $\omega_{\text{F1}}=0.5$ (Eq.~\ref{eq:reward_total}). All experiments use 4 NVIDIA H200 GPUs.

\paragraph{Training Datasets.}
For interleaved Supervised Fine-Tuning (SFT), we construct our dataset by sampling examples from Visual CoT~\cite{shao2024visual} and SPAR-7M~\cite{zhang2026from}, leveraging Gemini 3 Flash~\cite{team2024gemini} to synthesize 43k high-quality interleaved reasoning traces. For the Interleaved Reasoning Policy Optimization (IRPO) stage, we source multi-modal QA pairs from Vision SR1-47k~\cite{li2026visionsr} and the SAT~\cite{ray2025sat} dataset. In this RL phase, Gemini 3 Flash is utilized to automatically annotate the pseudo ground-truth sets of task-relevant visual modalities to supervise our F1-based token-selection reward. 

\paragraph{Evaluation Benchmarks.}
To comprehensively assess the visual reasoning capabilities of our model, we conduct experiments across a diverse set of vision-centric benchmarks using the standardized VLMEvalKit~\cite{duan2024vlmevalkit} framework, with \texttt{chatgpt-0125} serving as the judge model. We utilize V*~\cite{wu2024v} to evaluate the model's ability to localize and reason over fine-grained visual details in complex scenes. To assess geometric perception skills, including object counting, spatial relations, depth ordering, and distance estimation, we evaluate on CV-Bench~\cite{tong2024cambrian}. Furthermore, we employ BLINK~\cite{fu2024blink} to test diverse visual perception and reasoning capabilities across a wide spectrum of visual tasks. HRBench~\cite{wang2025divide} is used to measure high-resolution image understanding at 4K and 8K resolutions.

\subsection{Quantitative Evaluation}
\paragraph{Main Results.}

\begin{table}[t]
    \centering
    \caption{Modality selection accuracy across visual token types,
    where Prec., Rec., and F1 denote Precision, Recall, and F1-score.
    MIRA notably outperforms CoVT across modalities.}
    \label{tab:latent_token_eval}

    \resizebox{\columnwidth}{!}{%
    \begin{tabular}{lcccccc}
        \toprule
        \multirow{2}{*}{Token Type}
        & \multicolumn{3}{c}{CoVT}
        & \multicolumn{3}{c}{Ours} \\
        \cmidrule(lr){2-4}
        \cmidrule(lr){5-7}
        & Prec. & Rec. & F1 & Prec. & Rec. & F1 \\
        \midrule
        Segmentation
        & 0.65 & \textbf{0.98} & 0.78
        & \textbf{0.71} & \textbf{0.98} & \textbf{0.83} \\
        DINO
        & 0.57 & 0.45 & 0.50
        & \textbf{0.74} & \textbf{0.72} & \textbf{0.73} \\
        Depth
        & 0.41 & 0.85 & 0.55
        & \textbf{0.82} & \textbf{0.96} & \textbf{0.88} \\
        \midrule
        Total
        & 0.55 & 0.78 & 0.64
        & \textbf{0.75} & \textbf{0.89} & \textbf{0.81} \\
        \bottomrule
    \end{tabular}
    }
\end{table}

\begin{figure}[t]
    \centering
    \includegraphics[width=\columnwidth]{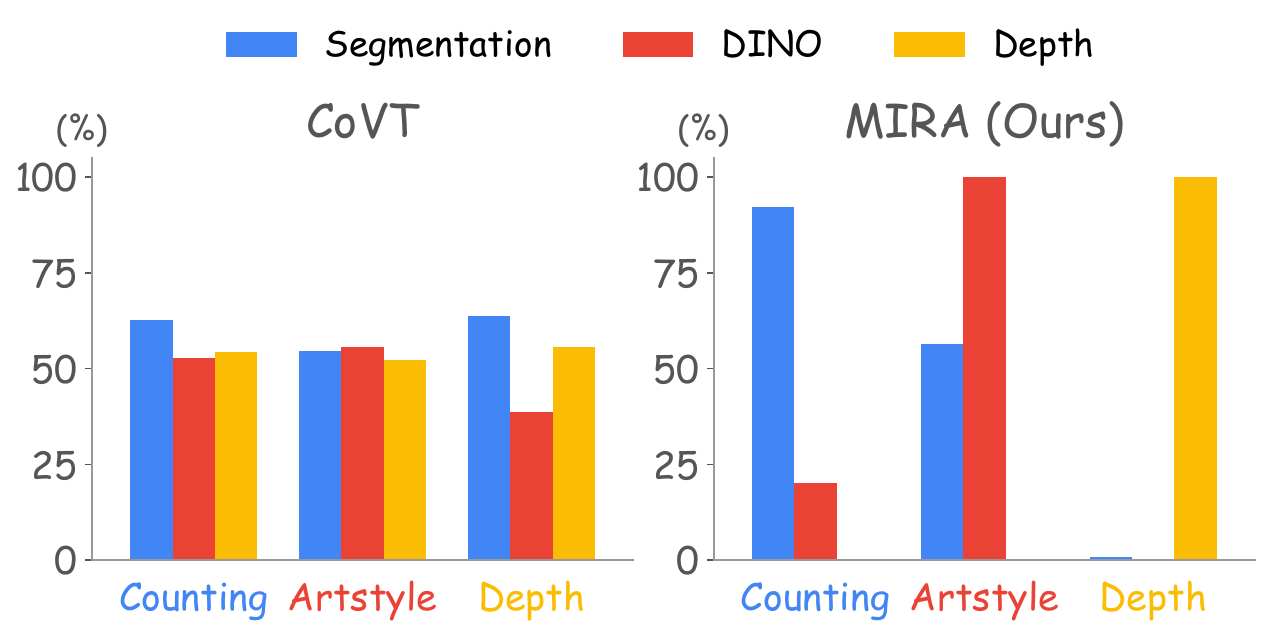}
    \caption{Visual token distribution across question types on BLINK.
    MIRA adaptively predicts task-relevant visual tokens, whereas CoVT
    exhibits a near-uniform distribution.}
    \label{fig:vsd}
\end{figure}

As shown in Table~\ref{tab:main_results}, we evaluate MIRA against closed-source models, VLM reasoning models~\cite{Qwen2.5-VL, ming2025ocean, yang2025r1}, and latent reasoning models~\cite{li2026latent, qin2025chain, wang2025monetreasoninglatentvisual, zhang2026crystal} across a diverse set of vision-centric benchmarks. Overall, MIRA outperforms the Qwen2.5-VL-7B baseline by 7.4 points on average. The largest improvements are observed on CV-Bench 3D, with notable gains on the Depth (+13.7) and Distance (+12.1) subtasks, resulting in an overall improvement of +12.8 points. Compared with VLM reasoning and latent reasoning models, MIRA achieves the highest overall performance, outperforming the second-best method, CrystaL, by 2.5 points.

\paragraph{Modality Selection Accuracy.}
To evaluate whether MIRA learns adaptive visual modality selection, we measure selection accuracy on a manually annotated test set of approximately 500 image-question pairs. For each example, humans annotate the visual modalities required to answer the question, providing an evaluation set independent of the Gemini-generated pseudo labels used during RL training. We compare MIRA with CoVT at a temperature of 0.7.

As shown in Table~\ref{tab:latent_token_eval}, MIRA consistently outperforms CoVT across all token types, with overall F1 improving from 0.64 to 0.81. The largest gains appear in DINO and Depth selection, where F1 increases from 0.50 to 0.73 and from 0.55 to 0.88, respectively. These results demonstrate that MIRA selects visual modalities that better align with human judgments of task-relevant evidence.

We further examine this adaptivity across BLINK tasks that emphasize different perceptual cues. As shown in Fig.~\ref{fig:vsd}, MIRA preferentially invokes Segmentation tokens for Counting, DINO tokens for Artstyle, and Depth tokens for Relative Depth. In contrast, CoVT exhibits less variation in modality usage across tasks. These patterns further support MIRA's ability to adapt visual modality selection to the perceptual demands of each task.

\paragraph{Gemini Pseudo-label Quality Verification.}
Since IRPO relies on Gemini-generated pseudo-labels
for modality-selection supervision, we assess their
quality against human annotations. Gemini achieves
a micro-F1 of 0.91, substantially outperforming
a keyword-based baseline (0.66). These results
indicate that the pseudo-labels closely align with
human judgments of task-relevant visual modalities.
Detailed results are provided in
Appendix~\ref{appendix:gemini_pseudo_label_quality}.

\begin{figure*}[t!]
    \centering
    \includegraphics[width=\linewidth]{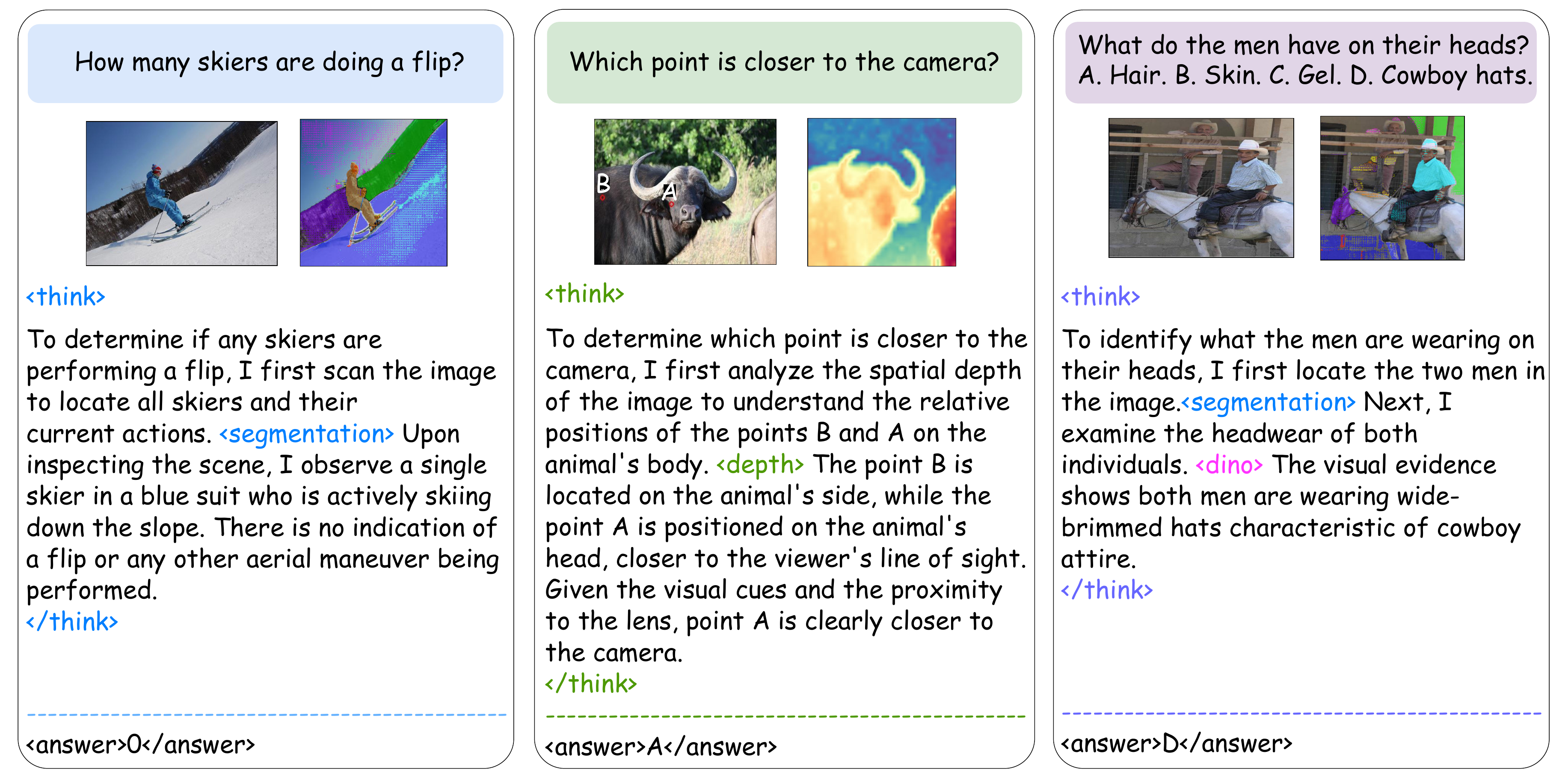}
    \captionof{figure}{Qualitative examples of MIRA’s adaptive latent token invocation across three tasks: object counting (left), depth estimation (center), and fine-grained object identification (right).}
    \label{fig:examples}
\end{figure*}

\subsection{Qualitative Results}
We evaluate MIRA's reasoning process through representative examples to illustrate its adaptive and flexible nature. Our analysis focuses on two advantages: adaptive latent token invocation and superior interpretability compared to template-based approaches. For visualization, we denote 8 consecutive \texttt{<|sam\_pad|>} tokens,
4 \texttt{<|depth\_pad|>} tokens, and 4 \texttt{<|dino\_pad|>} tokens
as \texttt{<segmentation>}, \texttt{<depth>}, and \texttt{<dino>},
respectively.

Fig.~\ref{fig:examples} illustrates how MIRA adaptively integrates latent visual tokens into its reasoning process. In the left example, MIRA invokes segmentation tokens to ground the skier's pose for accurate visual understanding. The center example uses depth tokens to assess the relative proximity of points A and B beyond ambiguous 2D cues. In the right example, MIRA first employs segmentation tokens to locate the subjects, followed by DINO tokens to extract fine-grained features for accurate object identification.

\begin{figure*}[t!]
    \centering
    \includegraphics[width=1\linewidth]{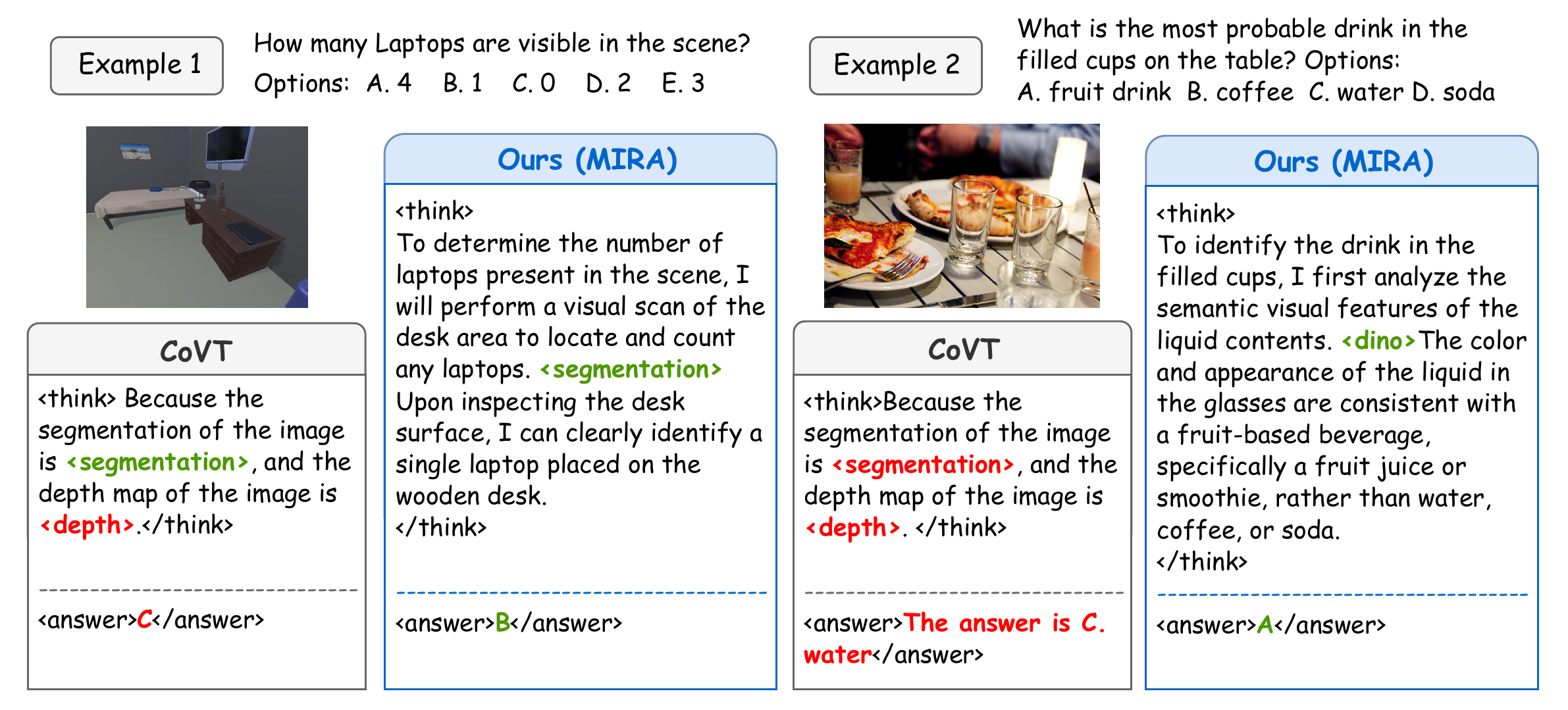}
    \captionof{figure}{Comparison between CoVT and our proposed MIRA on counting task and semantic recognition task, highlighting MIRA’s ability to adaptively select the most relevant visual tokens for different tasks instead of relying on rigid reasoning template.}
    \label{fig:compare_with_covt}
\end{figure*}

Fig.~\ref{fig:compare_with_covt} illustrates the structural advantage of MIRA over CoVT. Rather than forcing a fixed sequence of token invocations regardless of context, MIRA dynamically activates only the necessary latent tokens on demand. As shown in Fig.~\ref{fig:compare_with_covt} (left), MIRA accurately counts the laptops by invoking only segmentation tokens, while CoVT's rigid inclusion of depth tokens leads to a counting failure. In the right example, MIRA correctly identifies the drink via DINO tokens for semantic analysis, whereas CoVT's fixed pipeline defaults to an incorrect answer. These results highlight the importance of adaptive token selection for robust multimodal reasoning.

\begin{table*}[t]
\captionof{table}{Results for Stage-2 variants are reported as mean $\pm$ standard deviation
over three random seeds, all initialized from the same Stage-1 checkpoint.
The Stage-1 SFT baseline is reported from a single run.}
\centering
\small
\renewcommand{\arraystretch}{1.1}
\setlength{\tabcolsep}{4pt}
\resizebox{\linewidth}{!}{
\begin{tabular}{l cc ccccccc}
\toprule
& \multicolumn{2}{c}{Ablation} & & & \multicolumn{2}{c}{CV-Bench} & \multicolumn{2}{c}{HRBench} & \\
\cmidrule(lr){2-3} \cmidrule(lr){6-7} \cmidrule(lr){8-9}
Model & Rew. & Align. & V* & Blink & 2D & 3D & 4k & 8k & \textbf{Avg.} \\
\midrule
\multicolumn{10}{l}{\textit{Stage 1: Interleaved SFT}} \\
\addlinespace[2pt]
Interleaved SFT Only & -- & -- & 82.7 & 55.8 & 78.7 & 84.6 & 75.5 & 70.4 & 74.6 \\
\midrule
\multicolumn{10}{l}{\textit{Stage 2: IRPO}} \\
\addlinespace[2pt]
RL Variants & \xmark & \xmark & 82.9 ± 1.2 & 57.6 ± 0.1 & \underline{80.9 ± 0.1} & \underline{87.1 ± 0.9} & 74.8 ± 0.8 & 70.5 ± 0.5 & 75.6 ± 0.1 \\
& \xmark & \checkmark & \underline{83.1 ± 0.4} & 57.9 ± 0.8 & \textbf{81.1 ± 0.3} & \underline{87.1 ± 0.6} & 74.9 ± 0.5 & \textbf{72.1 ± 0.2} & \underline{76.0 ± 0.1} \\
& \checkmark & \xmark & 82.2 ± 0.9 & \underline{58.0 ± 0.8} & \textbf{81.1 ± 0.1} & \textbf{87.3 ± 0.4} & \underline{76.3 ± 0.9} & \underline{72.0 ± 0.4} & 76.1 ± 0.2 \\
\midrule
\rowcolor{gray!8} 
\textbf{Our Method} & \checkmark & \checkmark & \textbf{83.3 ± 0.6} & \textbf{58.6 ± 0.7} & \textbf{81.1 ± 0.2} & \textbf{87.3 ± 1.0} & \textbf{76.8 ± 0.8} & 71.7 ± 0.4 & \textbf{76.5 ± 0.2} \\
\bottomrule
\end{tabular}
}
\label{tab:ablations}
\end{table*}

\subsection{Ablation Study}

\paragraph{Component Ablation.}

In Table~\ref{tab:ablations}, we ablate the token-selection reward and alignment regularization in IRPO. All RL variants outperform the Stage-1 SFT baseline (74.6), supporting the benefit of policy optimization. Starting from standard GRPO (75.6), adding alignment regularization improves the average score to 76.0, while adding the token-selection reward yields 76.1. Combining both components achieves the highest average score of 76.5, indicating that modality-selection supervision and visual alignment regularization provide complementary benefits.

\paragraph{Effect of Token-Selection Reward on Modality Selection.}
\begin{table}[t]
    \centering
    \caption{Effect of the token-selection reward on modality selection. Precision, recall, and F1 scores are evaluated against human annotations. Introducing the reward improves modality-selection performance across all three visual token types.}
    \label{tab:reward_modality_selection}

    \resizebox{\columnwidth}{!}{%
    \begin{tabular}{lcccccc}
        \toprule
        \multirow{2}{*}{Token Type}
        & \multicolumn{3}{c}{w/o Token Reward}
        & \multicolumn{3}{c}{w/ Token Reward} \\
        \cmidrule(lr){2-4}
        \cmidrule(lr){5-7}
        & Prec. & Rec. & F1
        & Prec. & Rec. & F1 \\
        \midrule
        Segmentation
        & \textbf{0.71} & 0.88 & 0.79
        & \textbf{0.71} & \textbf{0.98} & \textbf{0.83} \\
        DINO
        & \textbf{0.94} & 0.33 & 0.49
        & \textbf{0.74} & \textbf{0.72} & \textbf{0.73} \\
        Depth
        & 0.54 & 0.85 & 0.66
        & \textbf{0.82} & \textbf{0.96} & \textbf{0.88} \\
        \midrule
        Total
        & 0.67 & 0.70 & 0.69
        & \textbf{0.75} & \textbf{0.89} & \textbf{0.81} \\
        \bottomrule
    \end{tabular}
    }
\end{table}

Standard outcome-based GRPO primarily supervises final-answer correctness and provides limited guidance on intermediate modality-selection decisions. Our token-selection reward explicitly supervises this intermediate perceptual process, encouraging the model to select appropriate visual modalities according to task requirements. To evaluate its effect, we compare modality-selection performance with and without the reward against human annotations, keeping alignment regularization enabled in both variants.

As shown in Table~\ref{tab:reward_modality_selection}, introducing the token-selection reward improves the overall micro-F1 against human annotations from 0.69 to 0.81. The largest gains are observed for DINO (0.49$\rightarrow$0.73) and Depth (0.66$\rightarrow$0.88), demonstrating more accurate selection of visual modalities relevant to the question, particularly for semantic and spatial reasoning. Together with the downstream improvement in Table~\ref{tab:ablations}, these results suggest that explicitly supervising intermediate perceptual decisions benefits both modality-selection accuracy and visual reasoning performance. This supports the value of guiding the model's intermediate modality choices in addition to rewarding final-answer correctness. Qualitative examples visualizing the effect of the token-selection reward are provided in Appendix~\ref{appendix:more_ablations}.

\section{Conclusion}
\label{sec:conclusion}

We present MIRA, a framework for adaptive interleaved reasoning that augments vision-language models with grounded visual latent tokens. Through Interleaved Supervised Fine-Tuning followed by Interleaved Reasoning Policy Optimization (IRPO), MIRA learns to adaptively invoke task-relevant visual modalities. IRPO combines an F1-based token-selection reward with visual alignment regularization to effectively guide modality selection while preserving perceptual fidelity. Unlike fixed visual-token reasoning approaches, MIRA dynamically integrates complementary perceptual representations according to the specific perceptual demands of each task. Extensive experiments show that MIRA outperforms strong baselines on diverse vision-centric benchmarks, achieving an average improvement of 7.4 percentage points over Qwen2.5-VL-7B while producing interpretable reasoning traces that integrate text with visually grounded latent representations.

\paragraph{Limitations.}
Our framework currently relies on three visual modalities (segmentation, DINO, and depth), which may not cover all perceptual needs of diverse reasoning tasks. Incorporating additional vision foundation models requires further training with corresponding alignment objectives. Moreover, teacher-generated reasoning traces and modality pseudo-labels may contain occasional inaccuracies. Future work will explore broader visual modalities and more robust supervision strategies.

\section{LLM Usage Statement}
\label{sec:llm_usage}

We used Gemini 3 Flash to synthesize interleaved reasoning traces for supervised fine-tuning and generate pseudo-labels for visual modality selection during reinforcement learning, as described in Section 3. We also used an LLM-based judge through VLMEvalKit for benchmark evaluation, as described in Section 4. Claude assisted with implementing parts of the method designed by the authors, and the generated code was manually reviewed and tested. Additionally, we used ChatGPT for language refinement. The authors take full responsibility for the final content, including all scientific claims, experimental results, and AI-assisted artifacts.
{
    \small
    \bibliographystyle{ieeenat_fullname}
    \bibliography{main}
}

\appendix
\clearpage
\section{Interleaved SFT Dataset Construction}
\label{appendix:interleaved_sft}

\subsection{Prompt Design for Interleaved SFT dataset}
\label{appendix:prompts}

We present the prompt templates used for the reasoning trace collection of the Visual CoT and SPAR datasets below. Note that for readability within the prompt examples, the placeholders \texttt{[segmentation]}, \texttt{[depth]}, and \texttt{[dino]} are used to denote the full sequences of 8 \texttt{<|sam\_pad|>}, 4 \texttt{<|depth\_pad|>}, and 4 \texttt{<|dino\_pad|>} tokens, respectively.

\paragraph{Visual CoT Prompt}
\label{subsec:visual_cot_prompt}

The following prompt (\texttt{VISUAL\_COT\_PROMPT}) was used for the Visual CoT dataset to elicit latent visual reasoning.

\begin{tcblisting}{
    breakable,
    colback=gray!5,
    colframe=gray!50,
    title=VISUAL\_COT\_PROMPT,
    fonttitle=\bfseries,
    listing only, 
    listing options={
        basicstyle=\scriptsize\ttfamily,
        breaklines=True,
        breakatwhitespace=False,
        breakindent=0pt,
        postbreak={},
        literate=
            {<|sam_pad|>}{{<|sam\_pad|>}}8
            {<|depth_pad|>}{{<|depth\_pad|>}}4
            {<|dino_pad|>}{{<|dino\_pad|>}}4,
        showstringspaces=false,
        columns=flexible,
        keepspaces=true
    }
}
You are given an image-based or diagram-based question.

Your task is to generate:
1. Textual reasoning that integrates visual perception.
2. Global visual perception tokens (latent visual reasoning).
3. A short final answer.

Rules:
- Use <think> for the reasoning.
- **MINIMAL VISUAL TOKEN USAGE:** Use visual tokens SPARINGLY.
- **ADAPTIVE TOKEN USAGE:**
  - **Simple Tasks:** Use EXACTLY ONE type of visual token (e.g., Counting -> SAM).
  - **Complex Tasks:** If the question involves Multi-step Reasoning 
    (e.g., "Shape of the object behind X"), you may use MULTIPLE distinct token 
    blocks (e.g., Depth + SAM).
- **GLOBAL SCOPE:** Visual tokens represent the **WHOLE IMAGE** features.
- **NO REDUNDANCY:** Do not stack tokens that provide the same information. Only combine tokens if they offer orthogonal information (e.g., SAM + Depth).
- **Fluency:** Integrate tokens naturally into the sentence structure.
- **MANDATORY TAGS:** Every response MUST start with <think> and conclude the final answer inside <answer>. These tags are strictly required for structural parsing and must not be omitted.
- **STRICT SPACING:** Between </think> and <answer>, there must be exactly two newlines (\\n\\n) and NO other characters, symbols, text, or horizontal rules.
- **TEXT-ONLY / TABLE / CHART EXCLUSION:** If the input is a text-based table, chart or purely textual information, do NOT use any visual tokens (SAM, Depth, or Dino). Visual tokens are only for image/diagram analysis.
Visual Token Selection Guide (Choose the Best Match):

1. **<|sam_pad|> (8 tokens) - [Counting / Locating objects]**
   - **Use Case:** Counting, Locating objects.

2. **<|depth_pad|> (4 tokens) - [Depth Only / Distance / Relative Position (front/behind)]**
   - **Use Case:** Questions PURELY about distance, relative position (front/behind).

3. **<|dino_pad|> (4 tokens) - [Semantics / Category / Material Identification / Reasoning]**
   - **Use Case:** Questions PURELY about category/material identification or reasoning.

Example 1 (Simple Counting -> SAM):
<think>
To count the vehicles, I scan the scene to locate all transport items. [segmentation]
I see a yellow dirt bike and a grey motorcycle. Total 2.
</think>

<answer>2</answer>

Example 2 (Simple Distance -> Depth):
<think>
The question asks which of the two marked points is closer to the camera. I consult the global depth map. [depth] The depth cues show point A is in the foreground, while point B is in the background.
</think>

<answer>A</answer>

Example 3 (Simple Category -> Dino):
<think>
To identify the material of the large block, I analyze the semantic texture features. [dino] The features indicate a metallic surface, not rubber.
</think>

<answer>Metal</answer>

Example 4 (Object Distance Comparison -> SAM + Depth):
<think>
The question asks which object is closer, the red sphere or the blue cube. I locate both objects. [segmentation] The red sphere is on the left and the blue cube is on the right. I check their depths. [depth] The red sphere is in the foreground, while the blue cube is in the background.
</think>

<answer>Red Sphere</answer>

Question: {question}
Answer Hint: {answer}
\end{tcblisting}

\paragraph{SPAR Prompt}
\label{subsec:spar_prompt}

The following prompt (\texttt{SPAR\_PROMPT}) was used for the SPAR dataset to elicit latent visual reasoning.

\begin{tcblisting}{
    breakable,
    colback=gray!5,
    colframe=gray!50,
    title=SPAR\_PROMPT,
    fonttitle=\bfseries,
    listing only, 
    listing options={
        basicstyle=\scriptsize\ttfamily,
        breaklines=True,
        breakatwhitespace=False,
        breakindent=0pt,
        postbreak={},
        literate=
            {<|sam_pad|>}{{<|sam\_pad|>}}8
            {<|depth_pad|>}{{<|depth\_pad|>}}4
            {<|dino_pad|>}{{<|dino\_pad|>}}4,
        showstringspaces=false,
        columns=flexible,
        keepspaces=true
    }
}
You are given a spatial perception and reasoning question based on an indoor scene image.

Your task is to generate:
1. Textual reasoning that integrates visual perception for spatial understanding.
2. Global visual perception tokens (latent visual reasoning) - use **TWO or MORE** types for spatial tasks.
3. A short final answer.

Rules:
- Use <think> for the reasoning.
- **ADAPTIVE TOKEN USAGE:**
    - **Simple spatial tasks**(e.g.,  a straightforward depth or distance query about a single 
    object): You MAY use **only ONE** visual token type if sufficient.
    - **Complex spatial tasks** (e.g., relative position between objects, BEV coordinates, 
    multi-object distance comparison): You SHOULD combine **at least TWO** visual token types 
    (e.g., SAM + Depth, or Dino + Depth).
- **GLOBAL SCOPE:** Visual tokens represent the **WHOLE IMAGE** features.
- **Fluency:** Integrate tokens naturally into the sentence structure.
- **MANDATORY TAGS:** Every response MUST start with <think> and conclude the final answer inside <answer>. These tags are strictly required for structural parsing and must not be omitted.
- **STRICT SPACING:** Between </think> and <answer>, there must be exactly two newlines (\\n\\n) and NO other characters, symbols, text, or horizontal rules.

Visual Token Selection Guide (Combine for Spatial Reasoning):

1. **<|sam_pad|> (8 tokens) - [Locating / Segmenting]**
   - Locate objects and identify object boundaries and positions in 2D.

2. **<|depth_pad|> (4 tokens) - [Depth / Distance / 3D Spatial Position]**
   - Estimate distances, relative depth (front/behind/closer/farther), 3D spatial relationships.

3. **<|dino_pad|> (4 tokens) - [Object Recognition / Semantic Identification / Reasoning]**
   - Identify object categories, recognize semantic features of objects, or 
   general visual reasoning/understanding.

Example 1 (Simple Depth Query -> Depth only):
<think>
The question asks for the dimensions of a single object.
I analyze the depth information to estimate the object's size in the scene. [depth]
Based on the depth cues, the pillow measures approximately 120 cm in length, 60 cm in width, and 30 cm in height.
</think>

<answer>The dimension set for pillow is 120 cm (length), 60 cm (width), and 30 cm (height).</answer>

Example 2 (Relative Position -> SAM + Depth):
<think>
The question asks about the relative position between two objects from the observer's perspective.
I first locate both objects in the scene. [segmentation]
The red bbox object is on the left side and the blue bbox object is on the right side of the image.
Now I analyze depth to determine their front/behind relationship. [depth]
The depth cues indicate the red object is closer to the observer at about 1.5 meters, while the blue object is farther at 2.3 meters.
</think>

<answer>The red object is to the left and closer to the observer than the blue object. It is perceived as closer.</answer>

Example 3 (Viewpoint Change Analysis -> SAM + Dino + Depth):
<think>
The question asks how the spatial relationship of an object changes when the observer moves to a new position.I first locate all marked objects and their spatial layout. [segmentation] The red bbox (treadmill) is on the left side, the green bbox (target position) is center, and blue bbox (facing direction) is on the right.I identify each object to understand the scene semantics. [dino] The features confirm: red=treadmill, green=chair, blue=tv in an exercise room. Now I analyze depth to reason about the spatial transformation after moving. [depth] From the original viewpoint, the treadmill is to the left and in front. After moving to the chair and facing the tv, the treadmill would shift to the right and remain in front.
</think>

<answer>Before moving, treadmill is to the left of the observer and in front. After moving to chair and facing tv, treadmill becomes to the right and remains in front.</answer>

Question: {question}
Answer Hint: {answer}
\end{tcblisting}

\subsection{Data Post-processing}
\label{subsec:post processing}

To ensure the structural integrity of our generated dataset, we implemented a strict rule-based post-processing mechanism. This automated stage discarded responses with improper formatting. Specifically, it filtered out instances that missed the mandatory \texttt{<think>} or \texttt{<answer>} tags, contained incorrect spacing, generated an incorrect number of latent visual tokens (e.g., failing to output exactly 8 tokens for \texttt{<|sam\_pad|>}, or 4 tokens for \texttt{<|dino\_pad|>} and \texttt{<|depth\_pad|>}), or violated other basic parsing constraints. 

\section{Gemini Pseudo-label Quality Verification}\
\label{appendix:gemini_pseudo_label_quality}

\begin{table}[H]
    \centering
    \caption{Agreement with human annotations for modality selection.
    We compare a keyword-based classifier with the Gemini-generated
    pseudo-labels used to supervise the token-selection reward.}
    \label{tab:pseudo_label_quality}

    \resizebox{\columnwidth}{!}{%
    \begin{tabular}{lcccccc}
        \toprule
        \multirow{2}{*}{Token Type}
        & \multicolumn{3}{c}{Keyword Baseline}
        & \multicolumn{3}{c}{Gemini Pseudo Labels} \\
        \cmidrule(lr){2-4}
        \cmidrule(lr){5-7}
        & Prec. & Rec. & F1
        & Prec. & Rec. & F1 \\
        \midrule
        Segmentation
        & 0.81 & 0.67 & 0.73
        & \textbf{0.88} & \textbf{0.98} & \textbf{0.93} \\
        DINO
        & 0.57 & 0.50 & 0.53
        & \textbf{0.83} & \textbf{0.99} & \textbf{0.90} \\
        Depth
        & 0.65 & 0.74 & 0.69
        & \textbf{0.82} & \textbf{0.98} & \textbf{0.89} \\
        \midrule
        Total
        & 0.69 & 0.63 & 0.66
        & \textbf{0.85} & \textbf{0.99} & \textbf{0.91} \\
        \bottomrule
    \end{tabular}%
    }
\end{table}

\paragraph{Evaluation Setup.}
To assess the reliability of the Gemini-generated pseudo labels used to supervise the token-selection reward, we manually annotate the task-relevant visual modalities for approximately 500 image-question pairs. These human annotations provide an independent reference for evaluating the quality of the generated modality labels. We additionally compare Gemini against a simple keyword-based
classifier, which predicts the required visual modalities based on
lexical cues in the question. Table~\ref{tab:pseudo_label_quality}
reports the precision, recall, and F1 scores with respect to the
human annotations.

\paragraph{Results.}
The results show that the pseudo labels generated by Gemini align closely with human annotations of task-relevant visual modalities, achieving a micro-F1 score of 0.91, compared with 0.66 for the keyword-based classifier. This gap indicates that identifying relevant visual modalities requires more than simply matching lexical cues in the question. The difference is especially clear for DINO, with the keyword baseline reaching an F1 score of only 0.53, compared with 0.90 for Gemini.
This suggests that the relevance of DINO is often implicit in the task rather than signaled by explicit keywords. Overall, these results indicate that the pseudo labels capture task-dependent information that is missed by simple keyword-based routing, making them a suitable source of supervision for adaptive modality selection in our framework.

\section{Additional Experiment Results}
\label{appendix:addition_experiment}

\subsection{Controlled Comparison with CoVT}

\begin{table}[H]
    \centering
    \caption{Controlled comparison between CoVT and MIRA after Stage-1 SFT.
    Both methods use the same SFT data, training budget, and evaluation protocol.
    Avg. is computed over all six benchmarks.}
    \label{tab:controlled_covt}

    \resizebox{\columnwidth}{!}{%
    \begin{tabular}{lccccccc}
        \toprule
        \multirow{2}{*}{Method}
        & \multirow{2}{*}{V*}
        & \multirow{2}{*}{BLINK}
        & \multicolumn{2}{c}{CV-Bench}
        & \multicolumn{2}{c}{HRBench}
        & \multirow{2}{*}{Avg.} \\
        \cmidrule(lr){4-5}
        \cmidrule(lr){6-7}
        & & & 2D & 3D & 4K & 8K & \\
        \midrule
        CoVT
        & 78.5 & \textbf{56.0}
        & 76.1 & 81.6
        & 72.5 & \textbf{71.1}
        & 72.6 \\
        MIRA (Stage 1)
        & \textbf{82.7} & 55.8
        & \textbf{78.7} & \textbf{84.6}
        & \textbf{75.5} & 70.4
        & \textbf{74.6} \\
        \bottomrule
    \end{tabular}%
    }
\end{table}

\paragraph{Evaluation Setup.}
We compare MIRA with CoVT under the same Stage-1 training setting. Both methods use the same image-question pairs and ground-truth answers, with the same training budget and evaluation protocol. CoVT follows its fixed visual-token pipeline, whereas MIRA performs adaptive interleaved visual reasoning. Table~\ref{tab:controlled_covt} reports the performance of both methods after Stage-1 SFT.

\paragraph{Results.}
As shown in Table~\ref{tab:controlled_covt}, MIRA improves the average score from 72.6 to 74.6 under the matched Stage-1 setting, with notable gains on V*, CV-Bench, and HRBench 4K. This suggests that adaptive interleaved visual reasoning provides a more effective reasoning paradigm than CoVT's fixed visual-token pipeline under the same SFT conditions.

\subsection{Robustness to Pseudo-Label Noise}
\begin{table}[t]
    \caption{Robustness to pseudo-label noise under the same-seed setting.
    We randomly corrupt the Gemini-generated modality labels to simulate
    different levels of supervision noise. Label F1 denotes the agreement
    between the corrupted labels and the original Gemini labels.}
    \label{tab:pseudo_label_noise}
    \centering
    \vspace{4pt}
    \begin{tabular}{lcc}
        \toprule
        \textbf{Pseudo-Label Setting}
        & \textbf{Avg.}
        & \textbf{$\Delta$ vs. Original} \\
        \midrule
        Original Gemini labels
        & \textbf{76.4}
        & -- \\
        Corrupted labels (F1 $\approx$ 0.75)
        & 76.2
        & -0.2 \\
        Corrupted labels (F1 $\approx$ 0.50)
        & 75.4
        & -1.0 \\
        \bottomrule
    \end{tabular}
\end{table}

Although the Gemini-generated modality labels show strong agreement with human annotations, they may still contain errors. To evaluate the sensitivity of IRPO to noisy supervision, we randomly flip binary modality labels to obtain approximately 0.75 and 0.50 F1 agreement with the original Gemini labels. Each setting is evaluated using a single training run with the same random seed and otherwise identical experimental settings. As shown in Table~\ref{tab:pseudo_label_noise}, the average performance decreases slightly from 76.4 to 76.2 under moderate corruption and to 75.4 under stronger corruption. These results suggest that MIRA tolerates moderate pseudo-label noise in this controlled setting, while more severe corruption leads to a larger performance decline.

\subsection{Inference Efficiency}
\label{appendix:inference_efficiency}
\begin{table}[ht]
\centering
\caption{
Average end-to-end inference time on 16 randomly sampled V* examples
under the same experimental setup.
}
\label{tab:inference_efficiency}
\begin{tabular}{lc}
\toprule
Method & Avg. Inference Time (s) \\
\midrule
CoVT          & \textbf{1.75} \\
PixelReasoner & 4.10 \\
MIRA          & \underline{2.96} \\
\bottomrule
\end{tabular}
\end{table}

\paragraph{Evaluation Setup.}
We further compare the inference efficiency of MIRA with CoVT and
PixelReasoner. We randomly sample 16 questions from the V* benchmark
and measure the end-to-end inference time of each method under the
same experimental setup.

\paragraph{Results.}
As shown in Table~\ref{tab:inference_efficiency}, MIRA averages 2.96 seconds per question, compared with 1.75 seconds for CoVT and 4.10 seconds for PixelReasoner. MIRA achieves lower latency than PixelReasoner, while offering stronger overall benchmark performance than CoVT at the cost of additional inference time. These results highlight a trade-off between inference efficiency and reasoning performance.

\subsection{Causal Analysis via Visual-Token Attention Masking}
\label{appendix:causal_analysis}
\begin{table}[H]
    \centering
    \caption{Causal intervention via attention masking.
    We prevent subsequent tokens from attending to the
    selected visual modality while preserving the original
    reasoning prefix. Accuracy drops indicate the contribution
    of generated visual representations to subsequent predictions.}
    \label{tab:causal_intervention}

    \resizebox{\columnwidth}{!}{%
    \begin{tabular}{llccc}
        \toprule
        Task & Masked Modality & Original & Masked & Drop (pp) \\
        \midrule
        Counting
        & SAM & 65.55 & 63.03 & 2.52 \\
        Relative Depth
        & Depth & 85.48 & 83.87 & 1.61 \\
        Art Style
        & DINO & 73.50 & 70.09 & 3.42 \\
        \bottomrule
    \end{tabular}%
    }
\end{table}
To examine whether generated visual tokens contribute to subsequent reasoning, we prevent subsequent tokens from attending to selected visual-token representations by masking their attention logits across all Transformer layers. We preserve the original reasoning prefix and allow subsequent generation to proceed freely under the attention mask.

\paragraph{Evaluation.}
We evaluate three BLINK subtasks: Counting, Relative Depth, and Art Style, targeting SAM, Depth, and DINO tokens, respectively. For each subtask, we compare original and masked predictions on the same eligible examples under identical decoding settings. We report answer accuracy and accuracy drop, treating unparseable final answers as incorrect.

\paragraph{Results.}
As shown in Table~\ref{tab:causal_intervention}, attention masking reduces accuracy by 2.52, 1.61, and 3.42 percentage points on Counting, Relative Depth, and Art Style, respectively. These results provide causal evidence that generated visual-token representations contribute to subsequent predictions, rather than merely appearing in the reasoning trace.

\subsection{Visualization of Token Reward Effect.}
\label{appendix:more_ablations}

\begin{figure*}[ht]
    \centering
    \includegraphics[width=1\linewidth]{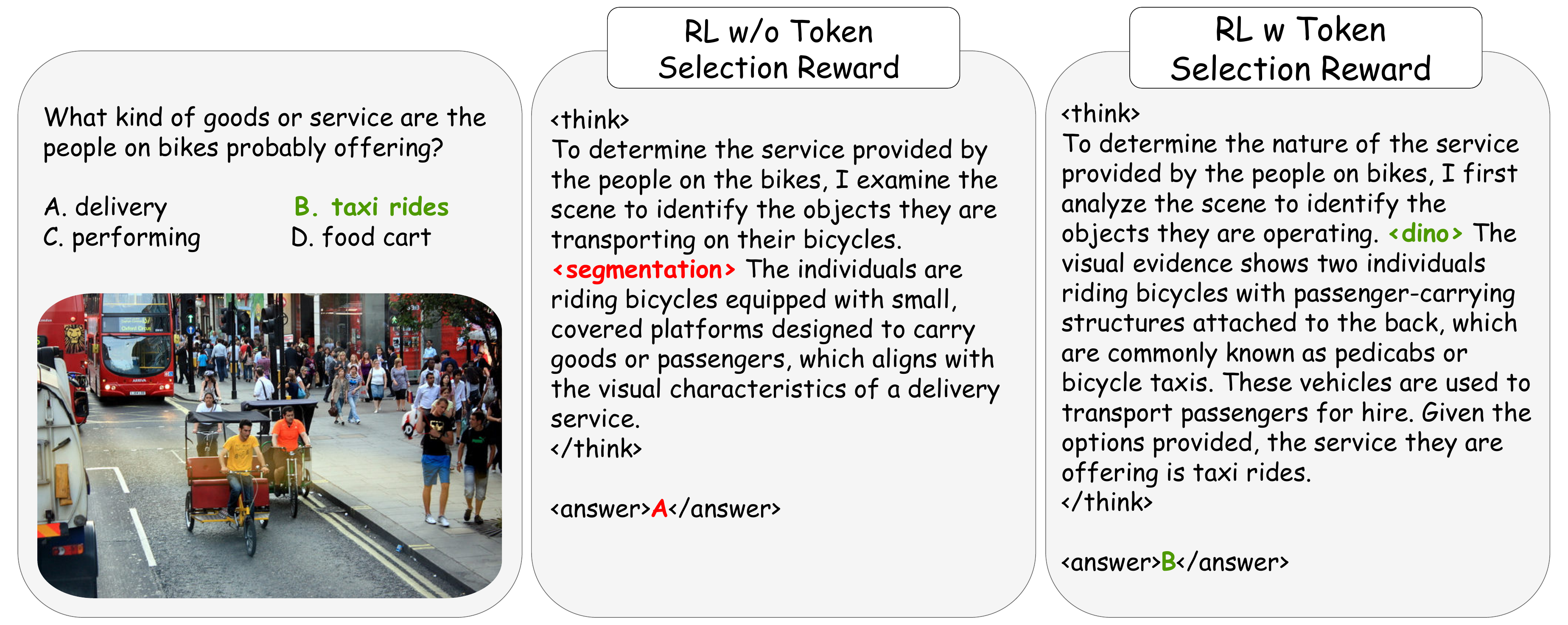}
    \captionof{figure}{Without the token-selection reward, the model misapplies segmentation tokens to a fine-grained recognition task, leading to an incorrect answer. With the token reward, the model correctly selects DINO tokens, producing accurate reasoning.}
    \label{fig:reward}
\end{figure*}

\begin{figure*}[th]
    \centering
    \includegraphics[width=1\linewidth]{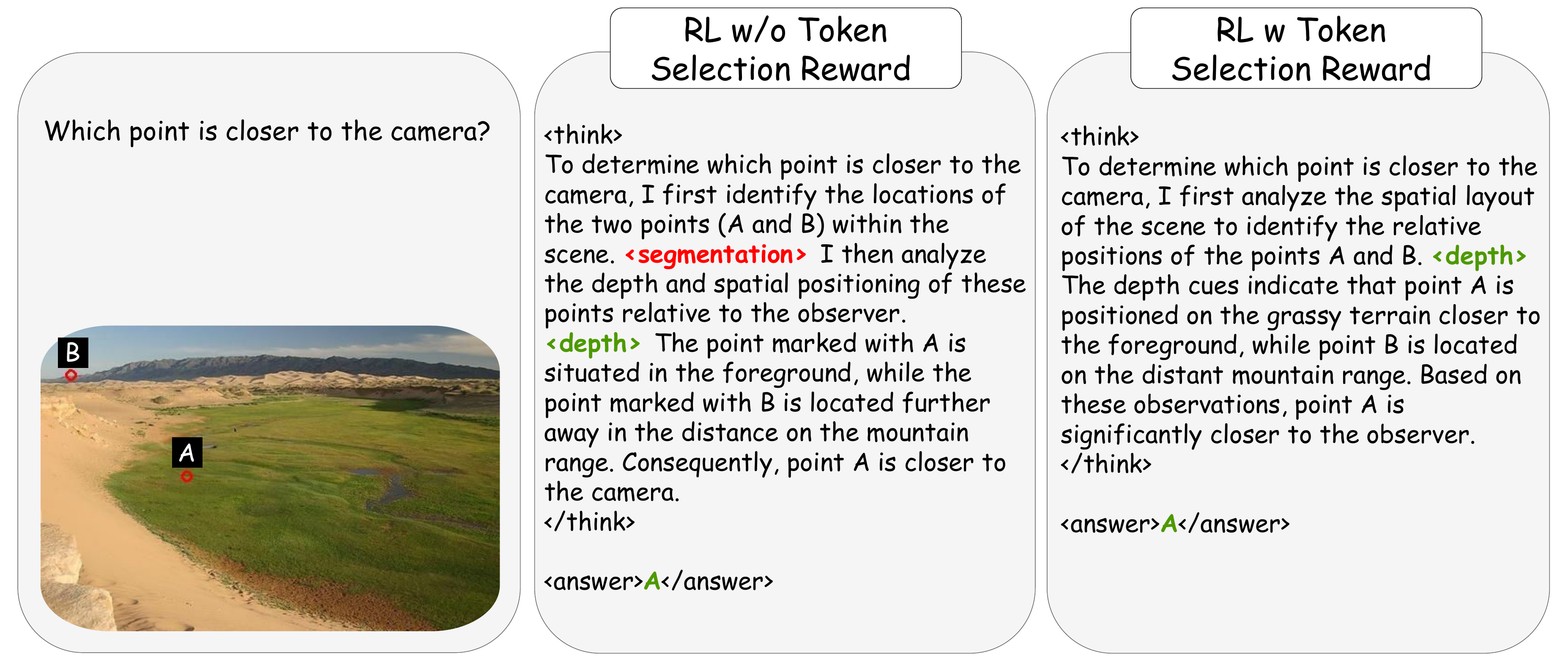}
    \captionof{figure}{The F1-based token-selection reward encourages the adaptive use of visual tokens. With the reward, the model learns to adaptively select depth tokens for depth estimation tasks, rather than redundantly invoking segmentation tokens.}
    \label{fig:appendix_reward}
\end{figure*}

To illustrate how the F1-based token-selection reward affects modality invocation, we compare reasoning traces with and without the reward in  Fig.~\ref{fig:reward} and Fig.~\ref{fig:appendix_reward}. Without it, the model relies on segmentation tokens, detecting bicycles but missing fine-grained semantics and producing incorrect predictions. With the reward, it selects DINO tokens to capture semantic details (e.g., pedicabs), yielding correct answers. The reward also discourages unnecessary visual token usage. As shown in Fig.~\ref{fig:appendix_reward} in the Appendix, the model relies solely on depth tokens when sufficient for spatial reasoning. Without the reward, it tends to invoke redundant visual tokens, making the reasoning trace less interpretable.


\clearpage

\twocolumn[{%
    \section{Further Results}
    \label{appendix:further_result}

    \begin{minipage}{\textwidth}
        \centering
        \includegraphics[
            width=\linewidth,
            height=0.8\textheight,
            keepaspectratio
        ]{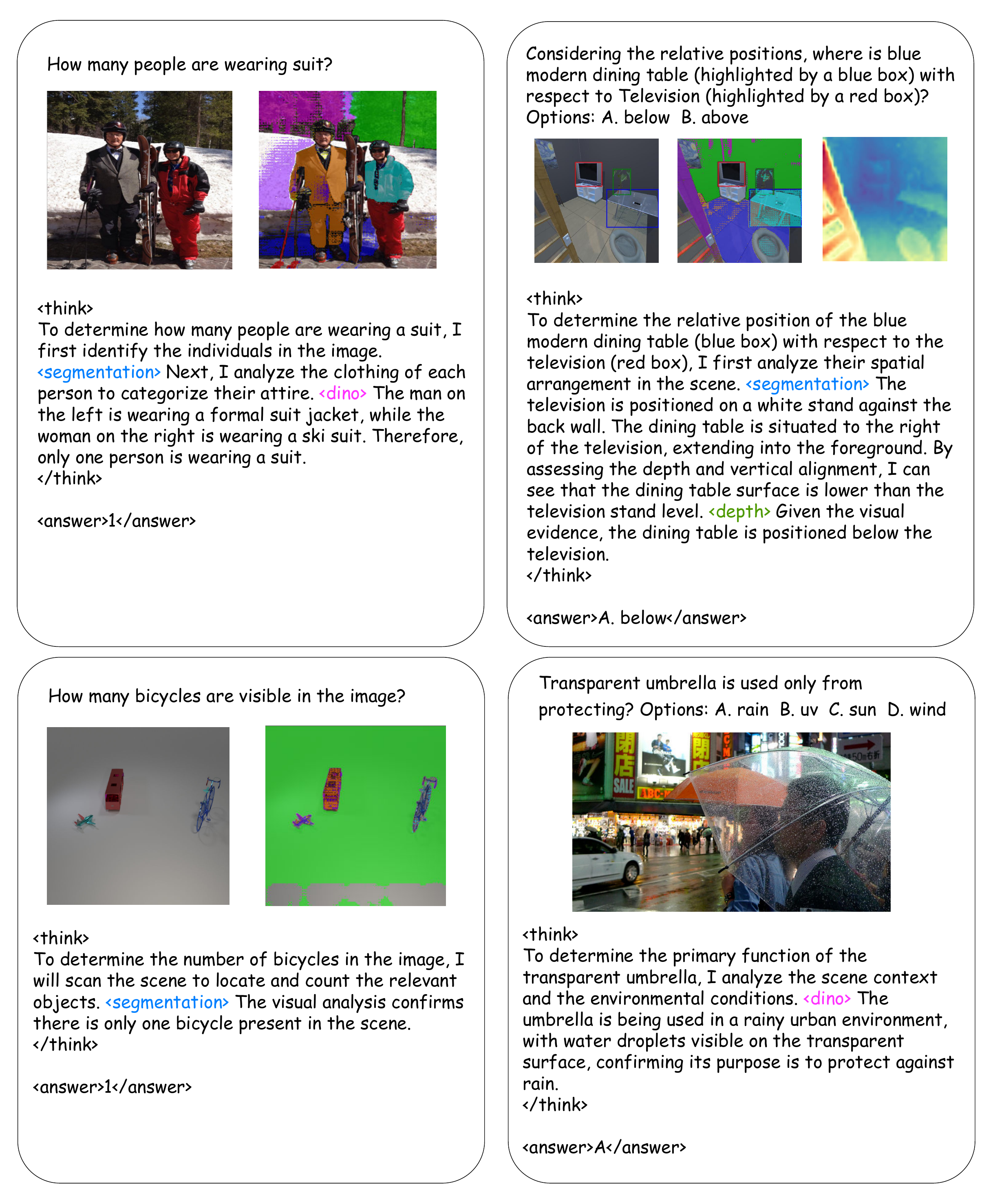}

        \captionof{figure}{
            More Qualitative Results of Our Model (MIRA)
        }
        \label{fig:appendix}
    \end{minipage}
}]

\clearpage

\end{document}